\documentclass[10pt,twocolumn,letterpaper]{article}
\usepackage[pagenumbers]{cvpr}
\usepackage{multirow}
\usepackage{colortbl}
\usepackage{tabularx}

\definecolor{cvprblue}{rgb}{0.21,0.49,0.74}
\usepackage[pagebackref,breaklinks,colorlinks,allcolors=cvprblue]{hyperref}
\hypersetup{pdfcreator={},pdfproducer={}}
\title{Video-PiD: One-Step High Resolution Streaming Pixel Diffusion Renderer for Video World Models}
\author{Xijun~Wang\textsuperscript{1,*}\quad
    Yizhen~Zhang\textsuperscript{2,*}\quad
    Zanwei~Zhou\textsuperscript{3}\quad
    Yuchi~Xu\textsuperscript{2}\quad
    Liangyu~Yuan\textsuperscript{3}\\
    Yicheng~Ji\textsuperscript{4}\quad
    Wenbo~Su\textsuperscript{2}\quad
    Xin~Li\textsuperscript{1}\quad
    Zhibo~Chen\textsuperscript{1}\quad
    Bo~Zheng\textsuperscript{2}\\[5pt]
    {\normalsize\textsuperscript{1}\,University of Science and Technology of China\quad
    \textsuperscript{2}\,Alibaba Group}\\
    {\normalsize\textsuperscript{3}\,Shanghai Jiao Tong University\quad
    \textsuperscript{4}\,Zhejiang University}
}
\makeatletter
\g@addto@macro\@maketitle{\begin{minipage}{\textwidth}
    \centering
    \includegraphics[width=\linewidth]{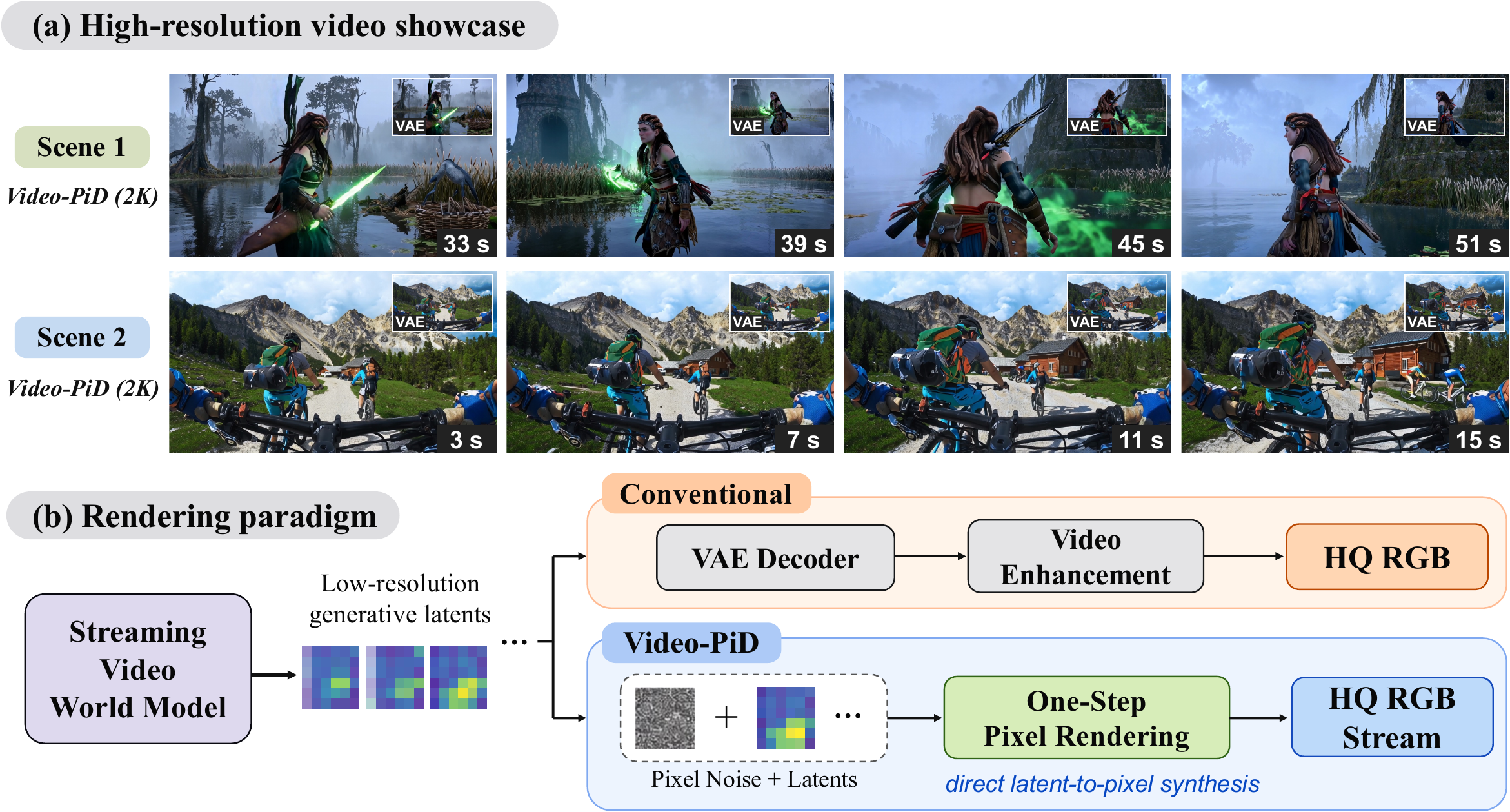}
    \vspace{-12pt}
    \captionsetup{hypcap=false}
    \captionof{figure}{\textbf{High-resolution video rendering from generative latents.}
    (a) Sampled frames illustrate natural outdoor and interactive-world scenes.
    (b) Video-PiD integrates latent decoding, upsampling, and detail synthesis through one-step pixel rendering.}
    \label{fig:teaser}
\end{minipage}
\vspace{5pt}
}
\makeatother

\begin{document}
\maketitle
\begingroup
\renewcommand{\thefootnote}{\fnsymbol{footnote}}
\footnotetext[1]{Equal contribution.}
\endgroup
\begin{abstract}
Interactive video world models require high-fidelity, temporally coherent visual feedback under tight latency constraints, yet low-resolution latents and accelerated sampling degrade visual quality.
Standard backends decode latents with a native VAE before applying separate video refinement, incurring sequential overhead.
We present \textbf{Video-PiD}, a streaming pixel-space diffusion renderer that directly maps generative latents to high-resolution, temporally coherent video in one forward pass per chunk, unifying decoding, upsampling, and detail synthesis.
A visual transformer organizes spatiotemporal context while a parallel causal pixel branch synthesizes fine detail, using block-causal attention and bounded state for continuous output.
Lightweight conditioning interfaces allow this shared renderer to support diverse upstream generators with different latent representations.
To build this rendering prior from scratch without pretrained video backbones, we use a perturbation-conditioned progressive curriculum across spatial, temporal, and multi-resolution stages.
We then adapt this prior to generated output distributions using generated inputs paired with enhanced pseudo-HQ targets, mitigating synthesis blur, visual hallucinations, and autoregressive flicker.
Finally, spatial and temporal adversarial post-training enables one-step rendering with fine visual detail and temporal coherence.
At $2560\times1440$ on GenRender-300, Video-PiD improves all four perceptual quality metrics across five video generators while achieving a \textbf{2.06--2.09$\boldsymbol{\times}$} speedup and reducing peak GPU memory by \textbf{8.1--11.2\%} over native VAE decoding followed by FlashVSR Plus Turbo.
\end{abstract}

\section{Introduction}
\label{sec:intro}

Interactive video world models and autoregressive video generators increasingly enable users to steer visual content through continuously updated actions and prompts~\cite{zhao2026minwm,yang2025longlive}.
To maintain responsive interaction, these systems often generate at modest resolutions with few-step sampling~\cite{yin2025slow,huang2026self}.
Modest generation resolutions can limit spatial detail~\cite{liu2026sol}, while autoregressive rollout can introduce temporal artifacts such as flicker~\cite{huang2026self}.
A central challenge is therefore to transform low-resolution generative representations into high-fidelity, temporally coherent video without compromising the latency and streaming requirements of interactive generation.

Standard output backends rely on a sequential decode-then-enhance pipeline, first reconstructing RGB frames via a native VAE before applying video super-resolution or generative refinement~\cite{zhuang2026flashvsr,liu2026sol}.
Pretrained diffusion refiners improve perceptual detail, but their backbones and additional encoding and decoding still add latency even with one-step inference~\cite{liu2026sol}.
Recent pixel-space generative decoding offers a promising alternative for images by casting latent decoding as conditional pixel generation, unifying decoding, upsampling, and detail synthesis~\cite{lu2026pid}.
However, extending this paradigm to interactive video introduces distinct challenges: maintaining temporal coherence across motion, supporting block-causal streaming with bounded state, and handling degraded latents produced by few-step generators.
Bridging this gap requires rethinking latent-to-pixel conversion as a unified, streaming video rendering process.

Our central insight is to treat latent-to-pixel conversion as a \emph{streaming generative rendering task}, jointly synthesizing high-resolution detail and its temporal continuity within a single forward pass per chunk.
We introduce \textbf{Video-PiD}, a pixel-space diffusion renderer that directly maps compact generative latents to high-resolution RGB video (Figure~\ref{fig:teaser}), unifying decoding, spatial upsampling, and detail synthesis in one output stage.
To achieve this efficiently, Video-PiD divides computation between a visual transformer and a parallel multiscale convolutional branch: the transformer organizes latent conditioning and spatiotemporal context on a compact grid, while the pixel branch preserves fine spatial hierarchies to synthesize local detail.
Block-causal attention and bounded state propagation maintain temporal coherence across chunks with constant memory over long horizons.
Finally, lightweight latent-specific interfaces project heterogeneous native representations (Wan2.1~\cite{wan2025wan}, Wan2.2~\cite{wan2025v22}, and MiniMax H3~\cite{minimax2026h3}) into a unified frame-aligned feature space, enabling a single rendering backbone to serve diverse upstream generators.

Learning this renderer from scratch requires preserving upstream content while synthesizing fine detail missing from compact latents.
Rather than relying on pretrained video diffusion backbones, we build a video rendering prior from random initialization via a perturbation-conditioned progressive curriculum.
Starting from clean high-quality images and videos, we construct degraded conditioning inputs through pixel-space degradations, frozen VAE encoding, and independent latent perturbations, training the renderer to recover high-resolution detail while preserving scene structure and motion.
This curriculum progressively expands across spatial, temporal, and multi-resolution stages up to 2K, teaching the model to generate fine detail that remains coherent through motion across scales.

We further adapt this rendering prior to generated output distributions and one-step streaming execution.
Specifically, we train on a hybrid dataset combining real high-quality targets with generated inputs paired with enhanced pseudo-HQ targets; real supervision anchors target appearance and motion, while generated pairs expose the renderer to deployment distributions affected by synthesis blur, visual hallucinations, and autoregressive flicker.
Block-causal adaptation then transitions the prior to bounded-context streaming, and one-step spatiotemporal adversarial post-training converts the learned flow prior into a single-step renderer per chunk, where spatial and video discriminators sharpen fine detail and enforce temporal coherence.

Video-PiD substantially improves the quality--latency trade-off of the complete output backend.
Starting from identical upstream latents, Video-PiD improves MUSIQ by \textbf{1.9--3.4} points across five generators on GenRender-300 and renders \textbf{2.06--2.09}$\times$ faster than native VAE decoding followed by FlashVSR Plus Turbo~\cite{yao2026flashvsrplus}, measured over the complete backend from input latents to $2560\times1440$ RGB video.
These gains enable responsive, high-fidelity visual feedback for interactive video world models and streaming generators. Our contributions are threefold:

\begin{itemize}
    \item \textbf{A one-step streaming pixel rendering architecture.} We introduce Video-PiD, a hybrid transformer--convolutional renderer that unifies decoding, spatial upsampling, and detail synthesis in one forward pass per chunk, combining block-causal streaming with bounded state and lightweight multi-latent interfaces.

    \item \textbf{Learning a video rendering prior from scratch.} We pair a perturbation-conditioned progressive curriculum with hybrid real/generated supervision, block-causal adaptation, and one-step spatiotemporal adversarial post-training to build a fast, artifact-resilient renderer without pretrained video backbones.

    \item \textbf{Superior quality--latency trade-off on complete backends.} Across five video world models and three latent spaces on GenRender-300, Video-PiD achieves higher visual quality and temporal coherence at substantially lower complete latent-to-RGB latency than sequential decode-then-enhance baselines.
\end{itemize}

\begin{figure*}[!t]
    \centering
    \includegraphics[width=\textwidth]{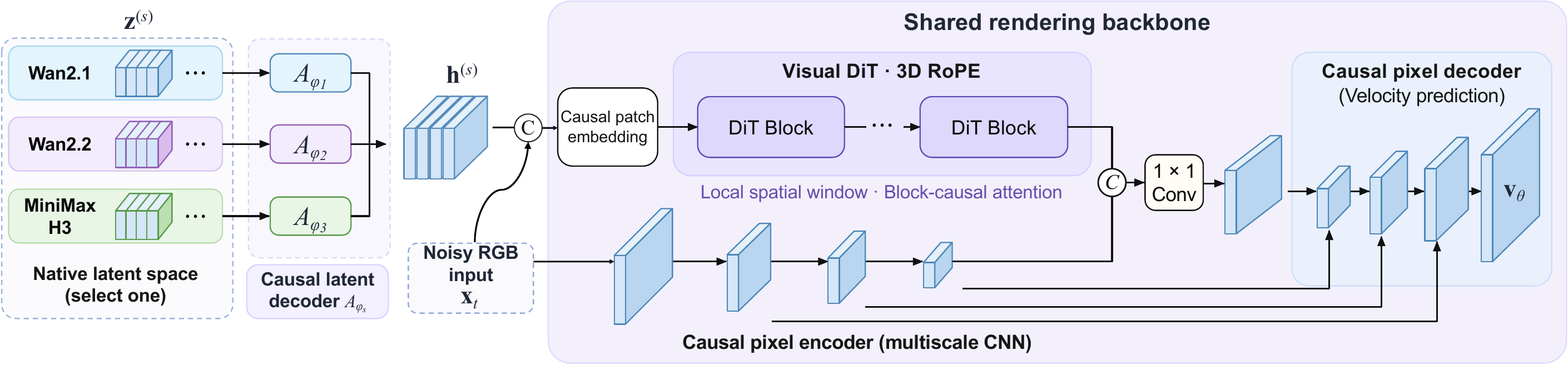}
    \caption{\textbf{Video-PiD velocity prediction network.}
    A latent-specific causal interface produces conditioning features for a shared Visual DiT and causal convolutional U-Net.
    The two branches fuse spatiotemporal context and multiscale pixel features to predict full-resolution velocity.
    Circled C denotes channel concatenation.}
    \label{fig:architecture}
\end{figure*}

\section{Related Work}
\label{sec:related_work}

\subsection{Generative Latent Decoding}
Generative decoders formulate latent-to-pixel conversion as conditional synthesis rather than deterministic regression.
Epsilon-VAE~\cite{zhao2024epsilon} introduces latent-conditioned denoising, while PiD~\cite{lu2026pid} unifies image decoding and spatial upsampling via pixel-space diffusion, using latents for structural guidance and a pretrained pixel prior for high-frequency detail.
Applying an image decoder independently to video frames leaves temporal consistency unmodeled, a known issue when adapting image upsampling to video~\cite{xu2025videogigagan,wang2025liftvsr}.
In the video domain, CDT~\cite{yang2025rethinking} explores causal diffusion decoding with feature caching, One-DVA~\cite{teng2026adaptive} pairs adaptive 1D latent compression with diffusion reconstruction, and CADRE~\cite{ramanana2026rethinking} co-designs causal video autoencoders with a shared diffusion decoder for interactive world models.
Unlike methods that require co-training custom tokenizers~\cite{chen2026videotok4d} or operate at native resolution, Video-PiD renders high-resolution, temporally coherent video directly from off-the-shelf generators' native latents in one step, connecting heterogeneous latent spaces to a shared rendering backbone via lightweight conditioning interfaces.

\subsection{Generative Video Enhancement}
Generative video super-resolution (VSR) and refinement synthesize high-frequency textures while enforcing temporal stability~\cite{wang2026relayvsr}.
Upscale-A-Video~\cite{zhou2024upscale} and StableVSR~\cite{rota2024enhancing} adapt pretrained image super-resolution diffusion models for temporal consistency, while VEnhancer~\cite{he2024venhancer} uses a pretrained video diffusion prior for space-time enhancement. All three use iterative denoising.
VideoGigaGAN~\cite{xu2025videogigagan} extends a generative image upsampler with temporal modeling and feature propagation. SeedVR2~\cite{wang2026seedvr2}, FlashVSR and FlashVSR+~\cite{zhuang2026flashvsr,yao2026flashvsrplus}, and SoL-Refiner~\cite{liu2026sol} reduce restoration cost with one-step inference.
Applied to a latent video generator, an RGB-input enhancer adds a separate stage after the generator's decoder. Latent-space refiners also encode the decoded video into their own latent space~\cite{wang2026seedvr2,liu2026sol}.
By contrast, Video-PiD eliminates this cascade by unifying decoding, upsampling, and detail synthesis in pixel space, learning its rendering prior from scratch through degradation- and perturbation-aware training followed by one-step spatiotemporal adversarial post-training.

\subsection{Streaming Video Generation and Decoding}
Autoregressive video diffusion enables continuous generation by restricting temporal visibility and caching historical states.
CausVid~\cite{yin2025slow} distills bidirectional video diffusion into a causal autoregressive generator, Self Forcing~\cite{huang2026self} bridges the train--test distribution gap via self-rollout with a rolling KV cache, and LongLive~\cite{yang2025longlive} supports real-time interactive long-video generation under dynamically updated prompts.
While these advances accelerate upstream latent synthesis, latent-to-pixel decoding can remain a bottleneck~\cite{kang2026flashdecoder,gu2026lightvae}.
At the decoding boundary, FlashDecoder~\cite{kang2026flashdecoder} employs a fixed temporal window and rolling cache to achieve constant-memory streaming decoding, but it targets standard native-resolution reconstruction rather than high-resolution generative detail synthesis from degraded few-step latents.
Video-PiD directly addresses this output bottleneck by combining block-causal attention and bounded multi-path state propagation with one-step high-resolution pixel rendering, substantially improving the quality--latency trade-off of the complete latent-to-RGB backend.

\section{Method}
\label{sec:method}

\begin{figure*}[!t]
    \centering
    \includegraphics[width=\textwidth]{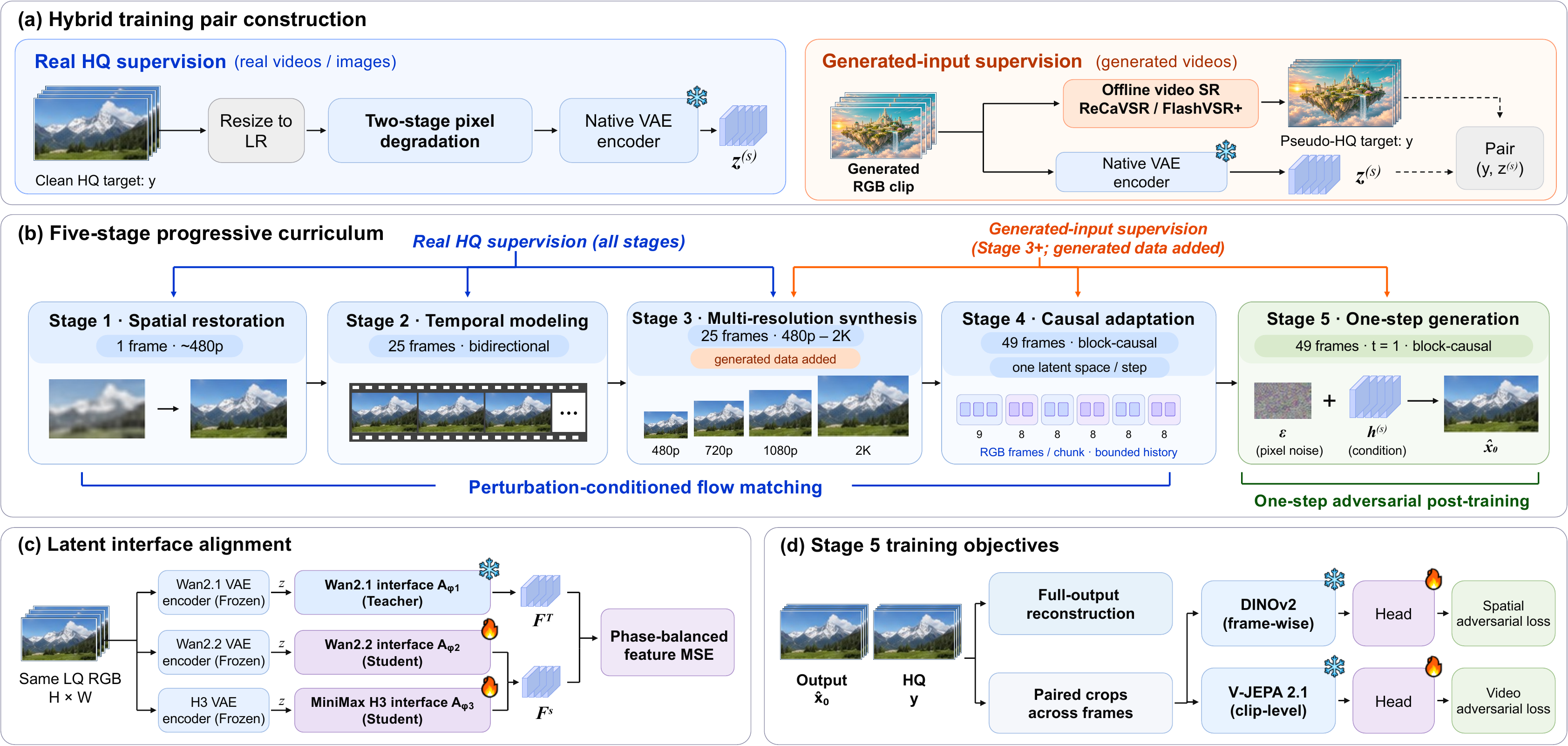}
    \caption{\textbf{Video-PiD training overview.}
    (a) Hybrid training pair construction.
    (b) Five-stage progressive curriculum.
    (c) Latent interface alignment after Stage 3.
    (d) Full-output reconstruction and spatial/video adversarial supervision.}
    \label{fig:training}
\end{figure*}

We present \textbf{Video-PiD}, a streaming pixel-space diffusion renderer that unifies latent decoding, spatial upsampling, and detail synthesis in one forward pass per output chunk.
We first formulate streaming latent-to-pixel rendering (Section~\ref{sec:streaming_formulation}), then describe the hybrid architecture and latent-specific conditioning interfaces (Section~\ref{sec:architecture}).
Sections~\ref{sec:curriculum} and~\ref{sec:one_step} detail the data construction and progressive curriculum for learning the rendering prior, and the adversarial post-training that enables one-step generation.

\subsection{Streaming Rendering Formulation}
\label{sec:streaming_formulation}

Given final denoised latents $\mathbf{z}^{(s)}$ from an upstream video generator, our goal is to synthesize a high-resolution RGB sequence at a requested spatial resolution $H\times W$.
Here, $s$ identifies the generator's native VAE latent space, such as Wan2.1, Wan2.2, or MiniMax H3.
These spaces differ in channel dimensions, spatial and temporal compression ratios, and normalization conventions.

To accommodate these differences, we associate each latent space with a lightweight conditioning interface $A_{\phi_s}$.
Each interface converts native latents into a common frame-aligned feature representation, which is spatially resized to the requested output grid: $\mathbf{h}^{(s)}=\operatorname{Resize}_{H,W}(A_{\phi_s}(\mathbf{z}^{(s)}))$.
The interfaces produce conditioning features for a shared rendering backbone that synthesizes RGB appearance and fine detail.

Rendering proceeds sequentially over output-frame chunks $I_k$.
For each chunk, we sample Gaussian noise $\boldsymbol{\epsilon}_{I_k}\sim\mathcal{N}(\mathbf{0},\mathbf{I})$ at the target resolution.
The final backbone predicts the velocity at flow time $t=1$, yielding the RGB output in a single forward pass:
\begin{equation}
\hat{\mathbf{x}}_{0,I_k}
=\boldsymbol{\epsilon}_{I_k}
-\mathbf{v}_{\theta}\bigl(
\boldsymbol{\epsilon}_{I_k},1,\mathbf{h}^{(s)}_{I_k}
\bigr).
\label{eq:streaming_rendering}
\end{equation}
Block-causal attention and causal convolutions restrict each chunk to currently available inputs and cached historical features.
The conditioning interface and shared pixel renderer together constitute the complete latent-to-RGB backend evaluated in this paper.

\subsection{Hybrid Architecture and Latent Interfaces}
\label{sec:architecture}

\paragraph{Rendering Backbone.}
As shown in Fig.~\ref{fig:architecture}, the renderer combines a Visual DiT~\cite{peebles2023scalable} for spatiotemporal context with a causal convolutional U-Net~\cite{ronneberger2015u} for pixel detail.
The DiT uses causal patch embedding to project the concatenated noisy RGB input $\mathbf{x}_t$ and aligned conditioning features $\mathbf{h}^{(s)}$ onto a compact spatiotemporal grid.
It uses 3D rotary position embeddings (RoPE)~\cite{su2024roformer,wan2025wan} and is modulated by the flow time $t$ and latent perturbation level $\sigma_{\mathrm{LQ}}$.
In parallel, the U-Net encodes $\mathbf{x}_t$ at multiple scales.
Its bottleneck features fuse with the DiT output, and its decoder uses multiscale skip connections to predict full-resolution pixel velocity.

\paragraph{Block-Causal Streaming with Bounded State.}
To support continuous low-latency output, Visual DiT restricts self-attention to a local spatial window paired with a block-causal temporal mask.
Each chunk $I_k$ has bidirectional intra-chunk visibility, while cross-chunk attention reads only a bounded window of immediately preceding temporal positions.
Across chunks, the renderer caches only bounded historical states---the recent key-value planes in Visual DiT alongside causal convolution histories and temporal stride phases in the conditioning and pixel branches---keeping per-chunk latency and peak memory constant over arbitrarily long horizons.

\paragraph{Lightweight Interfaces for Heterogeneous Latent Spaces.}
Upstream world models employ distinct native latent spaces, such as Wan2.1, Wan2.2, and MiniMax H3, which vary in channel width and spatiotemporal compression.
Rather than training separate renderers, we pair each space $s$ with a lightweight causal conditioning decoder $A_{\phi_s}$ that upsamples native latents into the unified frame-aligned feature space.
Using the Wan2.1 interface learned during multi-resolution training as a frozen teacher, we align additional interfaces on paired videos (Fig.~\ref{fig:training}(c)); details of the alignment loss are provided in the appendix.
Once aligned, all interfaces $A_{\phi_s}$ are frozen and used jointly to train the shared rendering backbone $\mathbf{v}_{\theta}$.

\subsection{Data Construction and Progressive Curriculum}
\label{sec:curriculum}
\label{sec:training_data}

Figure~\ref{fig:training}(a,b) summarizes our training pair construction and progressive curriculum.

\paragraph{Perturbation-Conditioned Flow Matching.}
To learn detail synthesis under imperfect conditions, we pair clean targets $\mathbf{y}$ with inputs constructed through two-stage pixel degradation, using blur, resampling, noise, compression, and sinc filtering as in high-order degradation modeling~\cite{wang2021real}.
We encode these inputs with a frozen native VAE and optionally mix the resulting latents $\mathbf{z}^{(s)}$ with independent Gaussian noise at a sampled strength $\sigma_{\mathrm{LQ}}$.
We use flow matching~\cite{lipman2023flowmatching}. Given $\mathbf{x}_t=(1-t)\mathbf{y}+t\boldsymbol{\epsilon}$, where $\boldsymbol{\epsilon}\sim\mathcal{N}(\mathbf{0},\mathbf{I})$, we train the renderer by matching the target velocity $\boldsymbol{\epsilon}-\mathbf{y}$:
\begin{equation}
\mathcal{L}_{\mathrm{flow}}=\mathbb{E}\!\left[\left\|\mathbf{v}_{\theta}(\mathbf{x}_t,t,\mathbf{h}^{(s)},\sigma_{\mathrm{LQ}})-(\boldsymbol{\epsilon}-\mathbf{y})\right\|_2^2\right].
\label{eq:flow_loss}
\end{equation}

\paragraph{Hybrid Training Dataset.}
We pair clean high-quality images and videos with synthetically degraded conditions to provide supervision for natural appearance and motion.
To expose the renderer to artifacts of few-step video generation, we further curate a generated subset from diverse video world models and autoregressive generators (details in the appendix).
Each generated example uses either a synthesized RGB clip or its native latent directly as the conditioning input, paired with a pseudo-HQ target produced by applying ReCaVSR~\cite{wang2026recavsr} or FlashVSR+~\cite{yao2026flashvsrplus} offline to the corresponding clip.
These inputs bypass synthetic pixel degradation, exposing the renderer to artifacts of generated videos~\cite{liu2026sol}, including flicker during autoregressive rollout~\cite{huang2026self}.

\paragraph{Progressive Training Curriculum.}
We train the renderer from scratch using the flow-matching objective above.
In Stage 1, we jointly train the rendering backbone and the Wan2.1 conditioning interface on single-frame restoration at approximately 480p to learn spatial detail synthesis.
Stage 2 extends training to 25-frame clips with bidirectional temporal attention, enabling temporally consistent detail recovery.
Stage 3 retains this setup, increases the output resolution from 480p to 2K, and introduces generated pairs alongside real HQ supervision.
After aligning the Wan2.2 and MiniMax H3 interfaces as described in Sec.~\ref{sec:architecture}, we freeze all three interfaces.
In Stage 4, we extend training to 49-frame clips, apply the block-causal mask, and sample one latent space per optimization step to adapt the shared backbone to bounded-state streaming.
The resulting causal flow model initializes the one-step adversarial post-training in Sec.~\ref{sec:one_step}.

\subsection{One-Step Adversarial Post Training}
\label{sec:one_step}

To replace multi-step denoising with single-step inference per chunk without sacrificing high-frequency detail, we post-train the causal flow model from Section~\ref{sec:curriculum} with a fixed flow time $t=1$ while retaining the block-causal mask and frozen conditioning interfaces.
Given target-resolution Gaussian noise $\boldsymbol{\epsilon}\sim\mathcal{N}(\mathbf{0},\mathbf{I})$, the renderer generates the full output in one forward pass,
$\hat{\mathbf{x}}_0=\boldsymbol{\epsilon}-\mathbf{v}_{\theta}(\boldsymbol{\epsilon},1,\mathbf{h}^{(s)},\sigma_{\mathrm{LQ}})$,
supervised by a squared $\ell_2$ reconstruction term over the full output and two adversarial losses (Fig.~\ref{fig:training}(d)):
\begin{equation}
\mathcal{L}_{G}=\|\hat{\mathbf{x}}_0-\mathbf{y}\|_2^2+\lambda_{\mathrm{adv}}\bigl(\alpha\,\mathcal{L}_{\mathrm{adv}}^{\mathrm{spatial}}+(1-\alpha)\,\mathcal{L}_{\mathrm{adv}}^{\mathrm{video}}\bigr).
\label{eq:one_step_loss}
\end{equation}

The spatial discriminator uses frame-wise features from frozen DINOv2~\cite{oquab2024dinov2}, and the video discriminator uses clip-level features from frozen V-JEPA~2.1~\cite{murlabadia2026vjepa21}.
Both branches train lightweight discriminator heads on features from multiple encoder layers using a hinge loss~\cite{miyato2018spectral}.
Using the same crop across frames and branches lets the spatial discriminator assess local texture and the video discriminator assess how those details evolve over time.

\begingroup
\setlength{\dbltextfloatsep}{8pt plus 2pt minus 2pt}
\AddToHookNext{env/figure*/after}{\linespread{0.95}\selectfont}
\section{Experiments}
\label{sec:experiments}

\subsection{Experimental Setup}
\label{sec:exp_setup}

\begin{table*}[t]
    \centering
    \begin{minipage}{0.94\textwidth}
    \centering
    \caption{\textbf{Perceptual quality on GenRender-300 and model execution cost at 2K ($2560\times1440$).}
    Runtime and peak GPU memory are measured on 200-frame 2K videos on one NVIDIA H800 GPU.
    FP denotes FlashVSR Plus Turbo; S2 denotes SeedVR2-3B; StreamRender-H3 is its Fast Causal H3 VAE decoder.
    \textcolor{red}{Red}/\textcolor{blue}{blue} indicate best/second-best results per group.}
    \label{tab:genrender300_2k}
    \small
    \setlength{\tabcolsep}{3.25pt}
    \renewcommand{\arraystretch}{1.05}
    \begin{tabularx}{\linewidth}{l>{\raggedright\arraybackslash}Xcccccc}
        \toprule
        \multirow{2}{*}[-2pt]{\textbf{Upstream generator}} &
        \multirow{2}{*}[-2pt]{\textbf{Output backend}} &
        \multicolumn{4}{c}{\textbf{Perceptual quality}} &
        \multicolumn{2}{c}{\textbf{Backend cost}} \\
        \cmidrule(lr){3-6}\cmidrule(l){7-8}
        & & MUSIQ $\uparrow$ & MANIQA $\uparrow$ & NIQE $\downarrow$ & DOVER $\uparrow$ &
        Time (s) $\downarrow$ & Peak (GiB) $\downarrow$ \\
        \midrule
        \multirow{6}{*}{\textbf{LingBot-World v2}} & Wan2.1 VAE + Bicubic & 59.3 & 0.483 & 5.46 & 0.623  & \textcolor{red}{\textbf{4.63}} & \textcolor{red}{\textbf{5.78}} \\
 & Wan2.1 VAE + FP & 66.0 & 0.549 & 4.43 & 0.697  & 25.28 & 30.44 \\
 & Wan2.1 VAE + S2 & \textcolor{blue}{67.1} & 0.551 & 4.31 & \textcolor{blue}{0.701}  & 252.79 & 63.69 \\
 & LightVAE-Lite + FP & 65.5 & 0.542 & 4.64 & 0.690  & 21.56 & 28.45 \\
 & LightVAE-Lite + S2 & 66.1 & \textcolor{red}{\textbf{0.553}} & \textcolor{blue}{4.25} & 0.699  & 248.96 & 61.64 \\
        \rowcolor[gray]{0.93}
        \cellcolor{white} & \textbf{Video-PiD} & \textcolor{red}{\textbf{68.5}} & \textcolor{blue}{0.552} & \textcolor{red}{\textbf{4.04}} & \textcolor{red}{\textbf{0.722}}  & \textcolor{blue}{12.11} & \textcolor{blue}{27.04} \\
        \midrule
        \multirow{6}{*}{\textbf{Alaya-Evoke}} & Wan2.1 VAE + Bicubic & 58.0 & 0.471 & 5.43 & 0.623  & \textcolor{red}{\textbf{4.63}} & \textcolor{red}{\textbf{5.78}} \\
 & Wan2.1 VAE + FP & 64.6 & \textcolor{blue}{0.548} & 4.46 & 0.682  & 25.28 & 30.44 \\
 & Wan2.1 VAE + S2 & \textcolor{blue}{66.3} & 0.541 & \textcolor{red}{\textbf{4.37}} & \textcolor{blue}{0.695}  & 252.79 & 63.69 \\
 & LightVAE-Lite + FP & 63.7 & 0.540 & 4.65 & 0.670  & 21.56 & 28.45 \\
 & LightVAE-Lite + S2 & 66.1 & 0.534 & 4.50 & 0.688  & 248.96 & 61.64 \\
        \rowcolor[gray]{0.93}
        \cellcolor{white} & \textbf{Video-PiD} & \textcolor{red}{\textbf{67.9}} & \textcolor{red}{\textbf{0.574}} & \textcolor{blue}{4.42} & \textcolor{red}{\textbf{0.712}}  & \textcolor{blue}{12.11} & \textcolor{blue}{27.04} \\
        \midrule
        \multirow{6}{*}{\textbf{SolarWM-5B}} & Wan2.2 VAE + Bicubic & 60.7 & 0.487 & 5.19 & 0.653  & \textcolor{red}{\textbf{4.33}} & \textcolor{red}{\textbf{7.41}} \\
 & Wan2.2 VAE + FP & 67.2 & 0.561 & 4.35 & 0.708  & 24.99 & 30.48 \\
 & Wan2.2 VAE + S2 & \textcolor{blue}{68.3} & \textcolor{blue}{0.571} & 4.25 & \textcolor{red}{\textbf{0.722}}  & 252.26 & 64.66 \\
 & LightVAE-Lite + FP & 66.6 & 0.558 & 4.32 & 0.700  & 21.98 & 28.82 \\
 & LightVAE-Lite + S2 & 67.5 & 0.560 & \textcolor{blue}{4.23} & 0.709  & 248.28 & 62.11 \\
        \rowcolor[gray]{0.93}
        \cellcolor{white} & \textbf{Video-PiD} & \textcolor{red}{\textbf{70.6}} & \textcolor{red}{\textbf{0.591}} & \textcolor{red}{\textbf{4.02}} & \textcolor{blue}{0.718}  & \textcolor{blue}{12.14} & \textcolor{blue}{27.90} \\
        \midrule
        \multirow{6}{*}{\textbf{Matrix-Game 3.0}} & Wan2.2 VAE + Bicubic & 61.7 & 0.493 & 5.13 & 0.667  & \textcolor{red}{\textbf{4.33}} & \textcolor{red}{\textbf{7.41}} \\
 & Wan2.2 VAE + FP & 66.8 & 0.568 & 4.28 & 0.715  & 24.99 & 30.48 \\
 & Wan2.2 VAE + S2 & \textcolor{blue}{69.2} & \textcolor{blue}{0.576} & \textcolor{blue}{4.15} & \textcolor{blue}{0.727}  & 252.26 & 64.66 \\
 & LightVAE-Lite + FP & 65.9 & 0.554 & 4.40 & 0.716  & 21.98 & 28.82 \\
 & LightVAE-Lite + S2 & \textcolor{red}{\textbf{69.3}} & 0.572 & 4.25 & 0.723  & 248.28 & 62.11 \\
        \rowcolor[gray]{0.93}
        \cellcolor{white} & \textbf{Video-PiD} & 69.1 & \textcolor{red}{\textbf{0.588}} & \textcolor{red}{\textbf{3.86}} & \textcolor{red}{\textbf{0.750}}  & \textcolor{blue}{12.14} & \textcolor{blue}{27.90} \\
        \midrule
        \multirow{6}{*}{\textbf{SolarWM-H3-33B}} & MiniMax H3 VAE + Bicubic & 63.1 & 0.519 & 4.90 & 0.695  & \textcolor{red}{\textbf{5.00}} & \textcolor{red}{\textbf{7.63}} \\
 & MiniMax H3 VAE + FP & 69.1 & 0.590 & 3.96 & 0.741  & 25.61 & 33.76 \\
 & MiniMax H3 VAE + S2 & \textcolor{red}{\textbf{71.4}} & 0.596 & \textcolor{blue}{3.77} & \textcolor{blue}{0.750}  & 252.44 & 66.17 \\
 & StreamRender-H3 + FP & 68.7 & 0.581 & 4.02 & 0.735  & 23.00 & 32.98 \\
 & StreamRender-H3 + S2 & 69.8 & \textcolor{red}{\textbf{0.598}} & 3.95 & 0.747  & 250.81 & 66.54 \\
        \rowcolor[gray]{0.93}
        \cellcolor{white} & \textbf{Video-PiD} & \textcolor{blue}{71.0} & \textcolor{blue}{0.597} & \textcolor{red}{\textbf{3.72}} & \textcolor{red}{\textbf{0.754}}  & \textcolor{blue}{12.42} & \textcolor{blue}{31.03} \\
        \bottomrule
    \end{tabularx}
    \end{minipage}
\end{table*}

\noindent\textbf{Training datasets.}
We sample images from MultiAspect-4K-1M~\cite{ye2025ultraflux}, Megalith-10M~\cite{ollin2024megalith}, and the first frames of a general-purpose video refinement corpus.
We sample video clips from the same refinement corpus, gameplay footage, and natural scenery videos.
These sources provide approximately 20.7M image candidates and 11.2M video records.
We additionally use 156,556 generated-input pairs, comprising 45,540 synthesized RGB clips and 111,016 native Wan2.1 latent sequences, with pseudo-HQ targets created by applying $4\times$ offline video super-resolution to the corresponding clips.
Section~\ref{sec:training_data} describes how we construct the training pairs, and the supplementary material further details the dataset source breakdown and sampling weights.

\noindent\textbf{Evaluation Benchmark and Protocol.}
GenRender-300 comprises 300 interactive cases across nine content domains, covering both first- and third-person viewpoints.
Each case provides an initial image, scene descriptions, and a timed action script.
Target durations range from 12 to 60 seconds, with 56 cases lasting at least 30 seconds.
We run each case once with each of five interactive video generators: LingBot-World v2~\cite{gao2026lingbotworldv2}, Alaya-Evoke~\cite{yin2026evoke}, Matrix-Game 3.0~\cite{wang2026matrixgame3}, and the Wan2.2 and MiniMax H3 variants of SolarWM~\cite{huang2026solarwm}.
This yields 1,500 latent sequences across three native latent spaces (Wan2.1, Wan2.2, and MiniMax H3).
For each generator--case pair, we pass the same final denoised latent sequence to every latent-to-RGB backend.
We compare direct rendering with Video-PiD against pipelines that decode the latents and then enhance the decoded video, using a common target resolution of $2560\times1440$ (2K) for every generator.

\paragraph{Implementation Details.}
\label{par:exp_implementation}
We train Video-PiD with AdamW~\cite{loshchilov2019adamw} and BF16 forward passes.
Stages 1--4 run for 50K, 200K, 30K, and 15K iterations at learning rates of $10^{-4}$, $3\times10^{-5}$, $2\times10^{-5}$, and $2\times10^{-5}$, respectively.
We align the Wan2.2 and MiniMax H3 interfaces for 20K iterations each, then sample uniformly across all three latent spaces.
Adversarial post-training runs for 1K iterations at a learning rate of $10^{-5}$, with global batch sizes of 128 for images and 16 for videos.
Further architecture and optimization settings are provided in the supplementary material.

\begin{figure*}[t]
    \centering
    \includegraphics[width=0.96\textwidth]{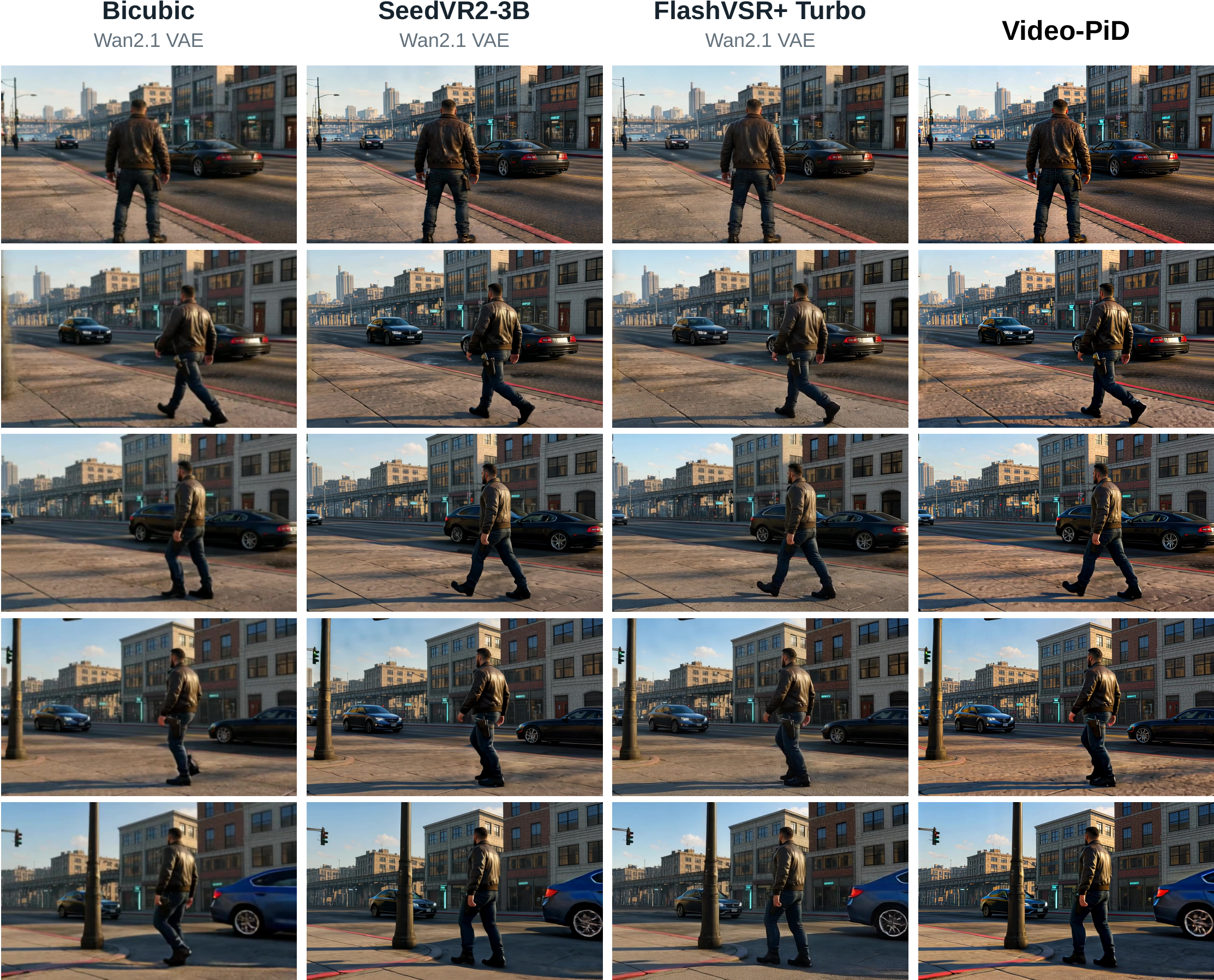}
    \caption{\textbf{2K rendering from Alaya-Evoke latents.}
    All methods receive the same generated latent sequence and produce $2560\times1440$ outputs.
    The first three columns use Wan2.1 VAE decoding followed by the indicated resizing or enhancement method; the last column uses Video-PiD.
    Rows show matched frames at different time points.}
    \label{fig:evoke_2k}
\end{figure*}

\subsection{Quality--Latency Comparison}
\label{sec:exp_quantitative}

\noindent\textbf{Baselines and metrics.}
We compare Video-PiD with cascaded backends that pair a native VAE or a compatible fast decoder with FlashVSR Plus Turbo~\cite{yao2026flashvsrplus} or SeedVR2-3B~\cite{wang2026seedvr2}.
We also include native VAE decoding followed by bicubic resizing as a low-cost reference.
For each generator, we compute MUSIQ~\cite{ke2021musiq}, MANIQA~\cite{yang2022maniqa}, NIQE~\cite{mittal2013niqe}, and DOVER~\cite{wu2023dover} on the same set of completed cases.
We measure backend time and peak GPU memory from the availability of the input latent to the completion of the full 2K RGB sequence.
This measurement includes decoding and enhancement for the cascades, conditioning and pixel synthesis for Video-PiD, and any resizing required to reach the target resolution.

\noindent\textbf{Quality and latency.}
At $2560\times1440$, Video-PiD improves all four quality metrics over native VAE decoding followed by FlashVSR Plus Turbo for all five generators (Table~\ref{tab:genrender300_2k}). It gains 1.9--3.4 MUSIQ points, renders $2.06$--$2.09\times$ faster, and uses 8.1--11.2\% less peak GPU memory. For example, on SolarWM-5B, it raises MUSIQ from 67.2 to 70.6 while reducing backend time from 24.99 to 12.14\,s.

Video-PiD remains $1.78$--$1.85\times$ faster than FlashVSR Plus Turbo paired with a fast decoder. Against the SeedVR2-3B cascades, it achieves competitive perceptual quality at a $20.2$--$20.9\times$ speedup. Across all compared backends, Video-PiD ranks first on 14 of the 20 generator--metric comparisons and has the lowest runtime and peak memory among backends that synthesize high-resolution detail.

\noindent\textbf{2K rendering comparison.}
Figure~\ref{fig:evoke_2k} compares four rendering backends that map the same low-resolution latent sequence generated by Alaya-Evoke to $2560\times1440$ video.
The cascaded baselines decode the latents with the Wan2.1 VAE and then apply bicubic resizing, SeedVR2-3B, or FlashVSR Plus Turbo, whereas Video-PiD directly renders the latents into 2K frames.
In the displayed examples, Video-PiD produces more distinct clothing folds, finer pavement textures, and crisper edges along windows and building facades.
Its richer color contrast separates the warm sunlit walls from the cooler street shadows and makes the blue vehicle more vivid.
These details remain visible across the sampled viewpoints as the character moves through the scene, giving the rendered frames a clearer, more textured appearance.

\subsection{Ablation Study}
\label{sec:exp_ablation}

The ablations test three design choices on held-out inputs: generated training pairs, the multiscale pixel branch, and one-step adversarial post-training. Within each comparison, we fix the input latents, output resolution, frame range, and initial pixel noise. We use MUSIQ and DOVER to assess perceptual quality and occlusion-masked warping error (WE) to assess temporal consistency.

\paragraph{Generated-input supervision.}
Table~\ref{tab:ablation_data} compares two variants resumed from the same Stage~2 checkpoint. The real-HQ-only control replaces generated RGB and native latent pairs with real HQ pairs matched in modality and resolution; the image-to-video ratio, clip length, and optimizer remain fixed. Both Stage~3 checkpoints use the same flow sampler on held-out Wan2.1 generated latents.
Generated pairs improve MUSIQ by 1.8 points and reduce WE by 9.5\%, improving perceptual quality and temporal consistency.

\par\medskip
\noindent\begin{minipage}{\columnwidth}
    \centering
    \captionsetup{type=table}
    \caption{\textbf{Effect of generated training pairs.} Both variants receive 10K Stage~3 updates from the same Stage~2 checkpoint.}
    \label{tab:ablation_data}
    \small
    \setlength{\tabcolsep}{4pt}
    \renewcommand{\arraystretch}{1.12}
    \begin{tabularx}{\columnwidth}{@{}>{\raggedright\arraybackslash}X*{3}{>{\centering\arraybackslash}p{0.18\columnwidth}}@{}}
        \toprule
        Training pairs & MUSIQ $\uparrow$ & DOVER $\uparrow$ & WE $\downarrow$ \\
        \midrule
        Real HQ only & 64.9 & 0.675 & 0.042 \\
        Real HQ + generated & \textbf{66.7} & \textbf{0.698} & \textbf{0.038} \\
        \bottomrule
    \end{tabularx}
\end{minipage}\par

\paragraph{Multiscale pixel synthesis.}
We replace the multiscale pixel branch with a linear head predicting an RGB velocity patch per DiT token (Table~\ref{tab:ablation}). Both variants share the Wan2.1 interface, patch embedding, and DiT width and depth. Training uses identical data and flow objectives for 50K, 50K, and 10K updates from scratch in Stages~1--3, respectively, with a single 1080p target in Stage~3 and matched inference steps.
The multiscale branch improves MUSIQ by 4.5 points and reduces WE by 44.2\%, enhancing rendering quality and temporal consistency.

\par\medskip
\noindent\begin{minipage}{\columnwidth}
    \centering
    \captionsetup{type=table}
    \caption{\textbf{Effect of the multiscale pixel branch.} Both architectures use the same shortened training schedule and render at 1080p.}
    \label{tab:ablation}
    \small
    \setlength{\tabcolsep}{4pt}
    \renewcommand{\arraystretch}{1.12}
    \begin{tabularx}{\columnwidth}{@{}>{\raggedright\arraybackslash}X*{3}{>{\centering\arraybackslash}p{0.18\columnwidth}}@{}}
        \toprule
        Variant & MUSIQ $\uparrow$ & DOVER $\uparrow$ & WE $\downarrow$ \\
        \midrule
        DiT + Linear & 59.8 & 0.622 & 0.077 \\
        Hybrid backbone & \textbf{64.3} & \textbf{0.674} & \textbf{0.043} \\
        \bottomrule
    \end{tabularx}
\end{minipage}\par

\paragraph{One-step post-training.}
Table~\ref{tab:ablation_posttrain} evaluates the effect of adversarial post-training on one-step rendering at 2K. We compare the Stage~5 renderer with its Stage~4 initialization at one step and include 4- and 20-step Stage~4 inference as iterative references. We compare reconstruction alone, either discriminator, and the full objective at one step. All Stage~5 variants share the Stage~4 checkpoint and match generator updates in the 1K-step recipe, accounting for discriminator warmup. Active adversarial terms retain their original generator loss weights. Aligned crops across consecutive frames reveal local texture and its stability through motion.
DINOv2 provides a larger MUSIQ gain, while V-JEPA 2.1 yields a larger WE reduction; combining them gives the best results among the one-step variants. The full model also exceeds the 20-step flow reference in MUSIQ and DOVER, with comparable WE (0.033 versus 0.032).

\par\medskip
\noindent\begin{minipage}{\columnwidth}
    \centering
    \captionsetup{type=table}
    \caption{\textbf{One-step post-training at 2K.} Stage~4 rows use the same flow checkpoint. Stage~5 variants share the same initialization and generator update budget.}
    \label{tab:ablation_posttrain}
    \small
    \setlength{\tabcolsep}{4pt}
    \renewcommand{\arraystretch}{1.12}
    \begin{tabularx}{\columnwidth}{@{}>{\raggedright\arraybackslash}Xcrrr@{}}
        \toprule
        Variant & Steps & MUSIQ $\uparrow$ & DOVER $\uparrow$ & WE $\downarrow$ \\
        \midrule
        \multicolumn{5}{@{}l}{\textit{Stage~4 flow model}} \\
        Flow inference & 1 & 63.2 & 0.660 & 0.050 \\
        Flow inference & 4 & 66.9 & 0.702 & 0.037 \\
        Flow inference & 20 & 68.4 & 0.720 & \textbf{0.032} \\
        \addlinespace[2pt]
        \multicolumn{5}{@{}l}{\textit{Stage~5 post-training}} \\
        Recon.\ only & 1 & 65.1 & 0.684 & 0.041 \\
        + DINOv2 & 1 & 67.5 & 0.704 & 0.039 \\
        + V-JEPA 2.1 & 1 & 66.2 & 0.710 & 0.034 \\
        + Both & 1 & \textbf{68.6} & \textbf{0.724} & 0.033 \\
        \bottomrule
    \end{tabularx}
\end{minipage}\par\bigskip

\let\vfill\relax
\par\vfill
\section{Conclusion}
\label{sec:conclusion}

We presented Video-PiD, a streaming pixel-space renderer that unifies latent decoding, upsampling, and detail synthesis in one forward pass per chunk, with a shared hybrid backbone supporting heterogeneous native latent spaces.
A perturbation-conditioned progressive curriculum, hybrid real/generated supervision, and adversarial post-training establish its video rendering prior from scratch and enable one-step generation.
Across five generators on GenRender-300, Video-PiD improves perceptual quality at $2560\times1440$ while achieving a $2.06$--$2.09\times$ speedup over native VAE decoding followed by FlashVSR Plus Turbo, measured across the complete latent-to-RGB backend.
The shared backbone and lightweight interfaces provide a common high-resolution output stage across generators, while bounded-state execution supports continuous streaming.
These results establish unified generative rendering as an efficient output stage for video world models.

\endgroup
\clearpage

{
    \small
    \bibliographystyle{ieeenat_fullname}
    \bibliography{main}
}

\end{document}